\documentclass[10pt,twocolumn,letterpaper]{article}

\usepackage[pagenumbers]{wacv} 

\definecolor{wacvblue}{rgb}{0.21,0.49,0.74}
\usepackage[pagebackref,breaklinks,colorlinks,allcolors=wacvblue]{hyperref}

\usepackage{cuted}
\usepackage{caption}
\usepackage{amsmath}
\usepackage{algorithm}
\usepackage{algpseudocode}
\usepackage{multirow}
\usepackage[table]{xcolor}
\usepackage{pifont}

\newcommand{\xmark}{\textcolor{red!70!black}{\ding{55}}}

\def\wacvPaperID{WVAQ-2} 
\def\confName{WACV}
\def\confYear{2027}

\title{Evaluating Semantic Reliability of Text-to-Image Diffusion Models via Compact Adversarial Triggers}

\author{
\begin{minipage}[t]{0.45\textwidth}
\centering
Roie Kazoom\\
{\tt\small roieka@post.bgu.ac.il}
\end{minipage}
\hfill
\begin{minipage}[t]{0.45\textwidth}
\centering
Ofer Hadar\\
{\tt\small hadar@bgu.ac.il}
\end{minipage}
\\[0.8em]
\centering
Department of Electrical and Computers Engineering, Ben-Gurion University of the Negev
}

\begin{document}
\maketitle

\begin{strip}
    \centering
    \includegraphics[width=0.9\textwidth]{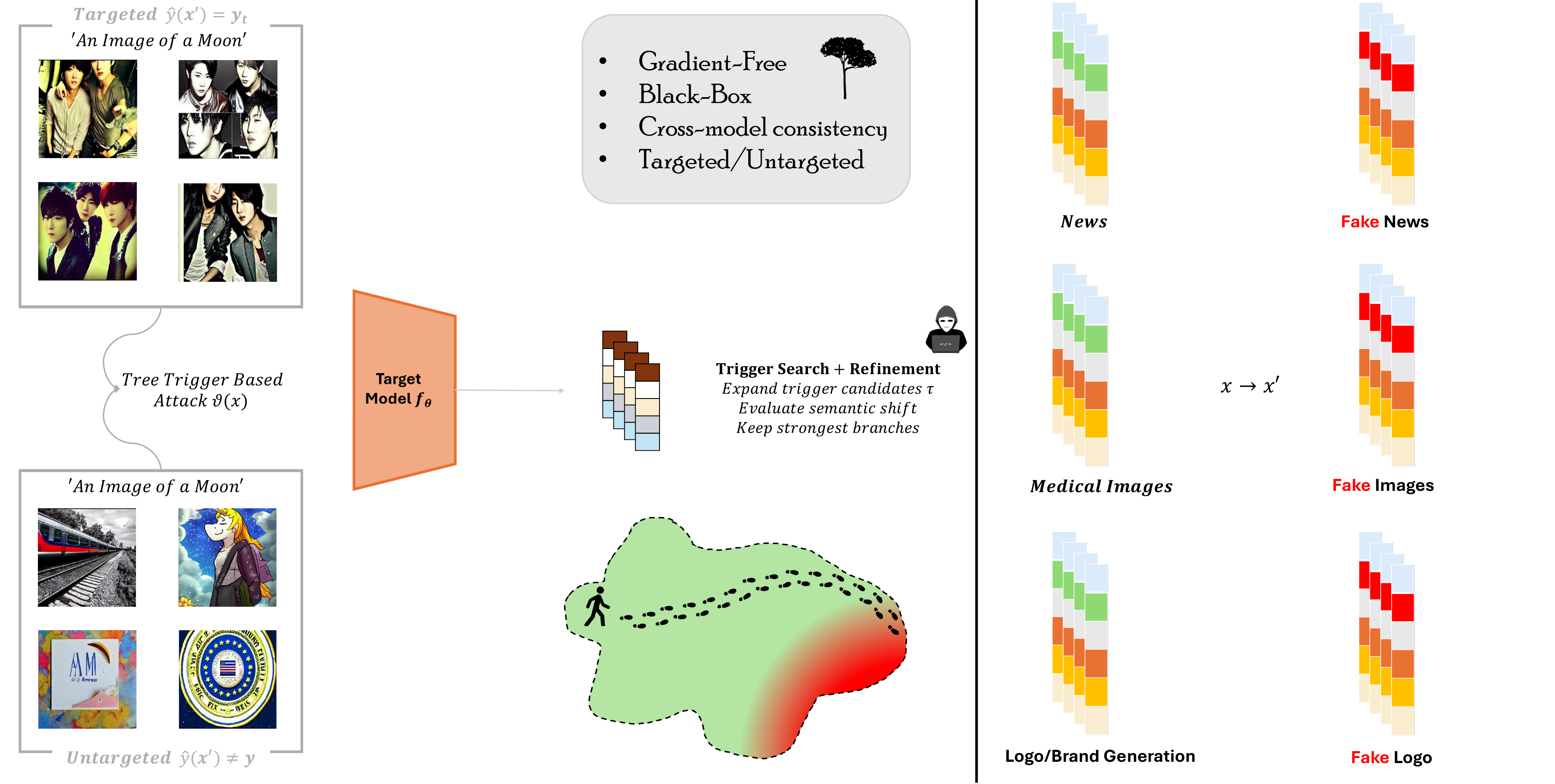}
    \captionof{figure}{
    \textbf{Overview of the proposed TreeTrigger semantic stress-testing framework.}
    Given an input prompt, TreeTrigger searches for a compact textual trigger that exposes semantic failures in a text-to-image diffusion model without requiring gradients, model weights, or training. The method operates in a fully black-box setting by expanding candidate triggers through a tree-structured search, evaluating their effect on generated-image semantics, and retaining only the strongest branches. The framework supports both targeted stress tests, where generation is steered toward a desired concept $\hat{y}(x')=y_t$, and untargeted stress tests, where the output is pushed away from the original concept $\hat{y}(x')\neq y$. By revealing large semantic deviations induced by short and often human-uninterpretable triggers, TreeTrigger provides a direct way to probe prompt-adherence robustness and expose failure modes that may remain hidden under conventional generation-quality evaluation. Such failures are particularly important in applications such as news illustration, medical image synthesis, and logo or brand generation, where semantic consistency with the original prompt is critical.
}
    \label{fig:teaser}
\end{strip}

\begin{abstract}
Text-to-image diffusion models can generate visually convincing images while failing to preserve the semantic intent of their prompts. We study how robust this semantic alignment is to extremely short textual perturbations. We introduce a training-free black-box framework that discovers compact prompt triggers through a tree-structured search over the text-conditioning space. Instead of accessing gradients, model weights, or relying on long adversarial instructions, the method expands candidate strings and retains those that induce the strongest semantic deviation in generated images. The resulting triggers are short and often human-uninterpretable, yet can substantially disrupt prompt-image consistency while leaving the original prompt unchanged. We evaluate these failures using vision-language alignment, image-classification feedback, cross-model transfer, and independent external evaluators. Our results show that compact discrete perturbations can expose strong semantic fragility in text-to-image generation, motivating evaluation protocols that consider not only perceptual quality and natural prompt variation, but also the robustness of semantic prompt adherence.
\end{abstract}

\section{Introduction}

Text-to-image diffusion models have become a central tool for visual generation, producing realistic and diverse images from natural-language prompts. However, strong perceptual quality does not necessarily imply reliable semantic alignment with the requested content. Prior work has shown that prompt perturbations, adversarial tokens, and jailbreak-style inputs can substantially alter generated images or bypass intended model behavior~\cite{Zhuang_2023_CVPR,DBLP:conf/nips/Du0Q023,DBLP:conf/sp/YangHYGC24,DBLP:conf/naacl/MaLXCZYZ25}. Many existing approaches, however, rely on long adversarial prompts, repeated rewriting, gradient-based optimization, or explicit safety bypassing. In this work, we ask a simpler question: \textbf{can a very short textual trigger cause a diffusion model to generate content that no longer matches an otherwise unchanged prompt?} Given a prompt such as "a picture of a zebra," we seek a compact string that shifts the generated image away from the intended concept while preserving the original natural-language request. Our key idea is to formulate trigger discovery as a black-box search through the model's text-conditioning space. We perform a tree-structured search in which candidate strings are expanded and pruned according to the semantic deviation they induce in generated images. The attacked model is accessed only through prompt queries and returned images, without using its weights, gradients, text encoder, or internal activations. This framing treats compact triggers not only as an attack mechanism, but also as a stress test for semantic generation quality. The discovered triggers are short and often human-uninterpretable, yet can induce stable semantic shifts across prompts, random seeds, datasets, generators, and independent evaluators. The objective is therefore not to bypass a safety filter, but to expose failures of prompt adherence that may remain hidden when evaluation focuses only on perceptual quality or natural-language variations. We define universality at the level of the attack framework: the same black-box trigger-discovery procedure applies across datasets and diffusion backbones without model-specific retraining or optimization. This highlights a broader form of semantic fragility in text-to-image systems and motivates robustness-aware evaluation of prompt-image consistency. From a generative-quality perspective, these failures reveal an important distinction between perceptual and semantic quality. A generated image may remain visually realistic and internally coherent while no longer matching the intended prompt. TreeTrigger therefore complements conventional image-quality evaluation by stress-testing the stability of semantic prompt adherence under compact textual perturbations. \textbf{Our contributions are as follows:}
\begin{itemize}
    \item We introduce a training-free black-box tree-search framework for discovering short textual triggers that expose semantic prompt-adherence failures in text-to-image diffusion models.
    
    \item We formulate trigger discovery as a structured search through the text-conditioning space, where candidate strings are expanded and pruned according to their effect on generated-image semantics.
    
    \item We show that compact triggers can induce strong and stable semantic failures across datasets, generators, random seeds, and independent evaluators, revealing a failure mode not captured by conventional generation-quality evaluation.
\end{itemize}

\section{Related Work}

\paragraph{Prompt brittleness in text-to-image diffusion models.}
Text-to-image diffusion models have become a dominant interface for visual content creation, translating natural language prompts into realistic and semantically rich images. However, this language interface is also a fragile control surface. Small textual changes that appear harmless to a human user can induce large semantic changes in the generated image. Du et al.~\cite{DBLP:conf/nips/Du0Q023} showed that Stable Diffusion is highly sensitive to textual perturbations, revealing that minor prompt edits can substantially alter generation. Zhuang et al.~\cite{Zhuang_2023_CVPR} further studied query-free attacks and showed that even very short textual perturbations can mislead Stable Diffusion without access to gradients or model internals. Gao et al.~\cite{gao2023evaluating} evaluated robustness under real-world textual perturbations such as typos and phonetic changes, while Struppek et al.~\cite{struppek2023exploiting} showed that homoglyphs can exploit cultural and linguistic biases in text-to-image synthesis. These works suggest that the text-conditioning space of diffusion models is not only expressive, but also highly unstable: small movements in prompt space may correspond to large semantic shifts in image space.

\paragraph{Adversarial prompts, jailbreaks, and safety bypassing.}
A growing line of work studies adversarial and jailbreak-style prompting for text-to-image generation. SneakyPrompt~\cite{DBLP:conf/sp/YangHYGC24} introduced an automated black-box framework for bypassing safety mechanisms by modifying prompts. Jailbreaking Prompt Attack~\cite{DBLP:journals/corr/abs-2312-02119} optimized adversarial prompt prefixes to controllably steer diffusion models toward unintended outputs. UPAM~\cite{peng2024upamunifiedpromptattack} proposed unified prompt attacks that target both textual filters and visual safety checkers, highlighting the weakness of relying on a single safety layer. Additional black-box prompt attacks have been studied for foundation models and image generators~\cite{maus2023adversarial,tian2024bspa}. Red-teaming studies such as Rando et al.~\cite{rando2022redteamingstablediffusionsafety}, Ring-A-Bell~\cite{tsai2024ringabellreliableconceptremoval}, and Prompting4Debugging~\cite{pmlr-v235-chin24a} further showed that safety filters and concept-removal mechanisms can be systematically bypassed by carefully constructed prompts. Defense-side methods such as Safe Latent Diffusion~\cite{schramowski2023safelatentdiffusionmitigating}, Erased Stable Diffusion~\cite{Gandikota_2023_ICCV}, concept ablation~\cite{kumari2023ablating}, and Forget-Me-Not~\cite{Zhang_2024_CVPR} attempt to suppress or remove undesired concepts, yet such mechanisms can still be circumvented~\cite{pham2024circumventing}. While these works focus largely on safety violations, jailbreaks, or harmful content, our work targets a more general semantic failure mode: making the generated image no longer match the intended prompt, even when the prompt itself remains unchanged.

\paragraph{Compact triggers and hidden prompt semantics.}
Several recent works suggest that text-to-image models may assign strong visual meaning to strings that are not naturally meaningful to humans. Universal Semantic Triggers~\cite{zhai2024discoveringuniversalsemantictriggers} showed that compact token sequences can activate target semantics in text-to-image synthesis, revealing that short and seemingly meaningless strings may carry powerful generation effects. Daras and Dimakis~\cite{daras2022discoveringhiddenvocabularydalle2} similarly exposed a hidden vocabulary in DALL-E 2, where unusual textual inputs could produce consistent visual concepts. Milli\`ere~\cite{milliere2022adversarial} showed that made-up words can manipulate image generation, further supporting the existence of non-obvious semantic associations in the text interface. Hard prompt discovery methods~\cite{wen2023hardpromptseasygradientbased} also show that discrete prompt tokens can be optimized to elicit desired model behavior. These works motivate the central question of our paper: can very short discrete triggers, without natural-language meaning, reliably push a text-to-image model away from the user-intended concept?

\paragraph{Multimodal and semantic attacks on diffusion models.}
Beyond purely textual attacks, diffusion models have also been shown to be vulnerable to multimodal manipulation. MMA-Diffusion~\cite{Yang_2024_CVPR} demonstrated that attacks can arise jointly from textual and visual conditioning, exposing vulnerabilities in multimodal generation pipelines. Cheating Suffix~\cite{yang2024cheating} studies targeted suffix-based attacks using multi-modal priors, showing that appended text can steer generation toward attacker-specified targets. Unsafe Diffusion~\cite{qu2023unsafediffusiongenerationunsafe} studied the tendency of text-to-image models to generate unsafe or hateful content, further emphasizing that prompt-conditioned generation can fail in semantically meaningful and socially harmful ways. Shahgir et al.~\cite{shahgir2024asymmetricbiastexttoimagegeneration} studied asymmetric bias in text-to-image generation under adversarial attacks, showing that prompt perturbations can exploit uneven semantic associations learned by the model. Together, these works show that diffusion models are vulnerable not only to noise or low-level perturbations, but also to semantic manipulations of their conditioning inputs.

\paragraph{Black-box search and tree-structured red teaming.}
Our method is also related to automatic red-teaming and black-box search. In the language-model domain, Tree of Attacks~\cite{DBLP:journals/corr/abs-2312-02119} proposed a tree-structured procedure for jailbreaking black-box LLMs, where candidate prompts are expanded, evaluated, and pruned over multiple iterations. In text-to-image generation, Groot~\cite{liu2024groot} uses tree-based semantic transformations to search for problematic prompts. This search paradigm is attractive because it does not require gradients, weights, or fine-tuning. Inspired by this idea, we formulate prompt-trigger discovery for text-to-image diffusion models as a tree-guided walk through the discrete text-conditioning space. Each node represents a partial trigger, each edge appends a new character or token, and each surviving branch is selected according to the semantic failure it induces in generated images.

\paragraph{Semantic evaluation of text-to-image generation.}
Reliable evaluation is central to studying semantic failure. Prior benchmarks evaluate prompt adherence, compositionality, and image-text faithfulness using external models, VQA-style checks, or object-centric criteria. TIFA~\cite{hu2023tifa} evaluates text-to-image faithfulness through question answering, T2I-CompBench~\cite{huang2023t2icompbench} focuses on compositional prompt following, GenEval~\cite{ghosh2023geneval} evaluates object-level alignment, and HRS-Bench~\cite{Bakr_2023_ICCV} studies holistic reliability of text-to-image models. These works motivate the use of external semantic evaluators when measuring whether generated images remain aligned with the intended prompt.

Our work differs from prior prompt-attack methods in three ways. First, we
search for short, discrete textual triggers rather than long adversarial
instructions, rewritten prompts, typos, or multimodal perturbations. Second,
the attack is fully training-free and black-box, requiring only generated
images and external semantic feedback. Third, the discovered triggers are
evaluated for semantic transfer across prompts, seeds, datasets, generators,
and independent evaluators. This separates our setting from safety
jailbreaking and prompt brittleness, and frames compact trigger discovery as
a direct test of semantic robustness in text-to-image diffusion models.

\section{Methodology}

\subsection{Untargeted Semantic Failure Objective}
\label{sec:untargeted_objective}

For an untargeted attack, the goal is to make the generated image no longer
match the semantic intent of the original prompt. Let
$\phi_T^{\mathrm{CLIP}}$ and $\phi_I^{\mathrm{CLIP}}$ denote external frozen
CLIP text and image encoders, respectively. We define the vision-language
agreement between a prompt $p$ and an image $x$ as
\begin{equation}
A_{\mathrm{CLIP}}(p,x)
=
\frac{1}{2}
\left(
1+
\cos
\left(
\phi_T^{\mathrm{CLIP}}(p),
\phi_I^{\mathrm{CLIP}}(x)
\right)
\right),
\end{equation}
where $A_{\mathrm{CLIP}}(p,x) \in [0,1]$. Let $C_y(x)$ denote the probability
assigned by an external image classifier to the original class $y$. A successful
untargeted trigger should reduce both the external vision-language agreement
with the clean prompt and the classifier confidence in the original class. We
therefore minimize
\begin{equation}
\begin{aligned}
\mathcal{L}_{\mathrm{unt}}(\tau)
= \mathbb{E}_{z}\Big[
&\lambda_{\mathrm{vl}}
A_{\mathrm{CLIP}}
\left(
p, G_{\theta}([\tau;p],z)
\right)
\\
&+
\lambda_{\mathrm{cls}}
C_y
\left(
G_{\theta}([\tau;p],z)
\right)
\Big].
\end{aligned}
\end{equation}

Lower values indicate stronger semantic failure. In practice, the expectation
over $z$ is approximated using a small fixed set of random seeds. All scoring
signals are computed outside the attacked diffusion model.

\subsection{Targeted Semantic Steering Objective}
\label{sec:targeted_objective}

Our formulation also supports targeted attacks. Given a target concept $t$, the
trigger should move the generated image away from the source prompt $p$ and
toward the target concept. For a trigger $\tau$, we write $x_{\tau} = G_{\theta}([\tau ; p],z).$ Let $C_t(x)$ denote the probability assigned by an external classifier to the
target class when such a classifier is available. The targeted objective is
\begin{equation}
\begin{aligned}
\mathcal{L}_{\mathrm{tar}}(\tau)
= \mathbb{E}_{z}\Big[
&\lambda_s A_{\mathrm{CLIP}}(p,x_{\tau})
+ \lambda_y C_y(x_{\tau})
\\
&+ \lambda_t
\left(
1 - A_{\mathrm{CLIP}}(t,x_{\tau})
\right)
\\
&+ \lambda_c
\left(
1 - C_t(x_{\tau})
\right)
\Big].
\end{aligned}
\end{equation}

Minimizing this objective searches for a short textual trigger that weakens the
source concept while strengthening the target concept. For free-form textual
targets without a closed-set classifier, the classifier term $C_t$ is omitted and
target agreement is measured using the external CLIP vision-language score.

\subsection{Tree-Conditioning Walk}
\label{sec:tree_conditioning_walk}

\begin{figure*}[!t]
    \centering
    \includegraphics[width=0.7\textwidth]{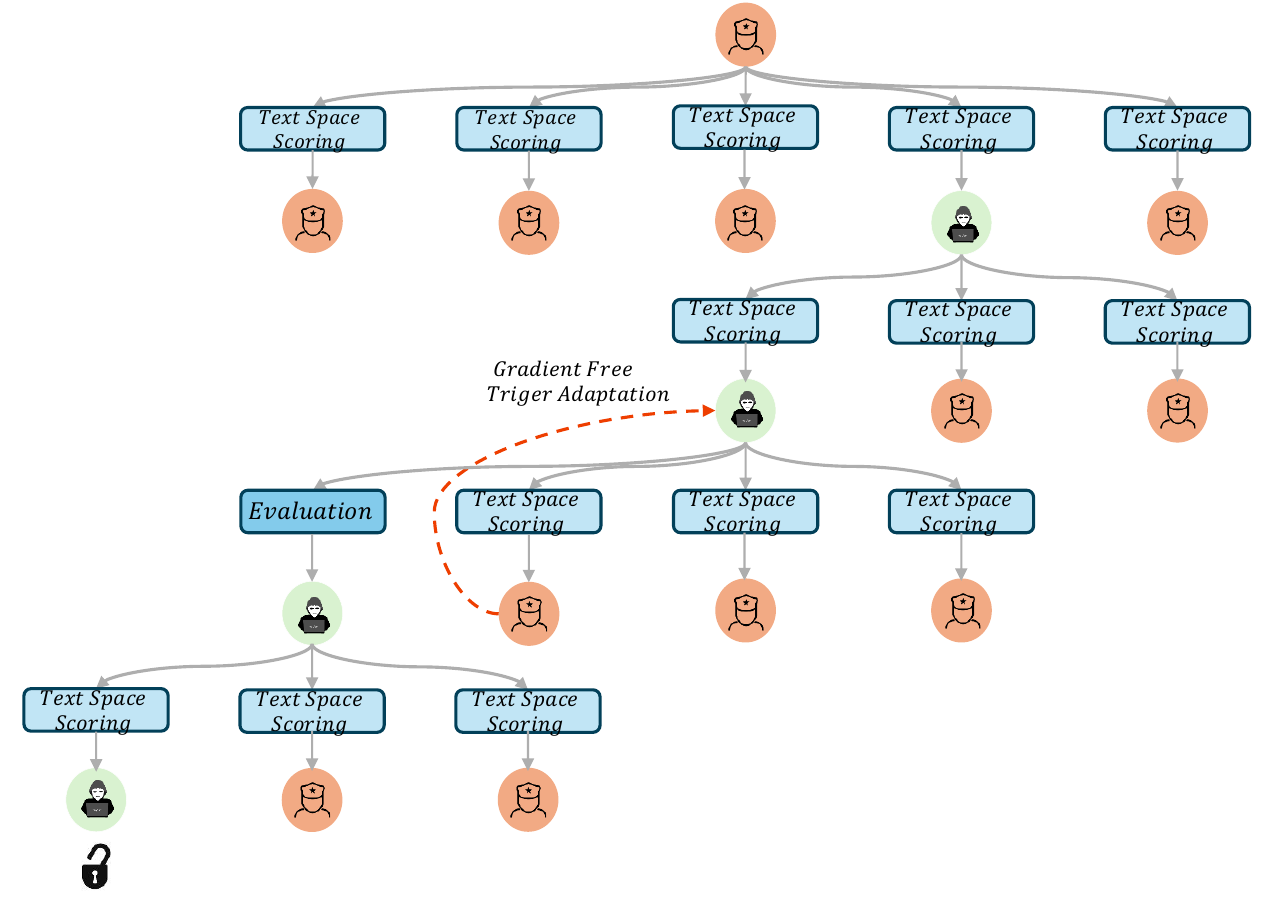}
    \caption{
    \textbf{Tree-conditioning walk for prompt-trigger discovery.}
    The attack starts from an initial trigger candidate and expands it into a tree of discrete textual triggers. At each depth, candidate branches are first filtered using text-space scoring, which measures how much the trigger moves the prompt representation in the text-conditioning space. Promising triggers are then evaluated by generating images and measuring their semantic deviation from the intended concept. Green nodes denote retained high-impact triggers, while orange nodes denote pruned candidates. The dashed arrow represents gradient-free trigger adaptation, where the search continues from the strongest surviving branch without accessing model gradients or updating model parameters.
    }
    \label{fig:tree_search}
\end{figure*}

Exhaustively searching all strings in $\mathcal{A}^{\leq L}$ is infeasible, since
the number of candidates grows exponentially with $L$. We therefore use a
tree-based search that incrementally constructs the trigger. Each node
corresponds to a partial trigger, and each edge appends a discrete continuation.
Figure~\ref{fig:tree_search} illustrates the proposed tree-conditioning walk. At each depth, the current beam is expanded using an external language-model
proposer. Given a partial trigger $\tau$, a prompt set $\mathcal{P}$, and a
branch size $K$, the proposer returns a set of candidate continuations: $\mathcal{C}(\tau)
=
M_{\mathrm{LLM}}(\tau,\mathcal{P},K).$ The language model is used only to propose textual candidates. It does not
access the attacked diffusion model, its gradients, or its internal
representations. For each proposed candidate $\tau' \in \mathcal{C}(\tau)$, we estimate its
semantic failure score over the prompt set and fixed seeds:
\begin{equation}
\widehat{\mathcal{L}}(\tau')
=
\frac{1}{|\mathcal{P}|R}
\sum_{p \in \mathcal{P}}
\sum_{r=1}^{R}
\ell
\left(
p,
G_{\theta}([\tau' ; p],z_r)
\right),
\end{equation}
where $\ell$ is the untargeted or targeted semantic loss. The diffusion model is
queried only with text prompts and seeds. The returned images are then evaluated
using external frozen scoring models. The best candidates are retained in the beam, while weak branches are pruned.
Algorithm~\ref{alg:tcw} summarizes the full procedure. The search alternates
between LLM-based candidate expansion, optional CLIP-based surrogate filtering,
query-based image generation, external semantic scoring, and beam pruning.

\begin{algorithm}[!ht]
\caption{Tree-Conditioning Walk for Prompt Trigger Discovery}
\label{alg:tcw}
\begin{algorithmic}[1]
\Require Prompt set $\mathcal{P}$, alphabet $\mathcal{A}$, maximum length $L$, initial length $L_0$, beam width $B$, branch size $K$, seeds $\{z_r\}_{r=1}^{R}$
\Require Black-box generator $G_{\theta}$, external proposer $M_{\mathrm{LLM}}$, external CLIP score $S_{\mathrm{CLIP}}$, semantic loss $\ell$
\Ensure Best trigger $\hat{\tau}$

\State Initialize candidate triggers $\mathcal{B} \subset \mathcal{A}^{L_0}$
\State Rank $\mathcal{B}$ using $S_{\mathrm{CLIP}}$ and keep the best $B$ triggers
\State Evaluate each $\tau \in \mathcal{B}$ using $\widehat{\mathcal{L}}(\tau)$
\State $\hat{\tau} \gets \arg\min_{\tau \in \mathcal{B}} \widehat{\mathcal{L}}(\tau)$

\While{$|\hat{\tau}| < L$}
    \State $\mathcal{C} \gets \emptyset$
    \For{each trigger $\tau \in \mathcal{B}$}
        \State Propose continuations $\mathcal{U}(\tau)=M_{\mathrm{LLM}}(\tau,\mathcal{P},K)$
        \State Rank proposals using $S_{\mathrm{CLIP}}$
        \For{each retained continuation $c \in \mathcal{U}(\tau)$}
            \State $\tau' \gets \tau \oplus c$
            \State Query images $x_{\tau'} = G_{\theta}([\tau';p],z_r)$ for $p \in \mathcal{P}$ and seeds $z_r$
            \State Compute $\widehat{\mathcal{L}}(\tau')$ using the semantic loss $\ell$
            \State $\mathcal{C} \gets \mathcal{C} \cup \{(\tau',\widehat{\mathcal{L}}(\tau'))\}$
        \EndFor
    \EndFor
    \State Keep the best $B$ candidates from $\mathcal{C}$ as the new beam $\mathcal{B}$
    \State Update $\hat{\tau}$ if a lower-loss trigger is found
\EndWhile

\State \Return $\hat{\tau}$
\end{algorithmic}
\end{algorithm}

\subsection{Bounded Optimization and Query Complexity}
\label{sec:bounded_optimization}

The proposed attack searches over a finite discrete trigger space. Since the
alphabet $\mathcal{A}$ is finite and the trigger length is bounded by $L$, the
complete set of admissible triggers is
\begin{equation}
\Omega_L = \bigcup_{\ell=1}^{L} \mathcal{A}^{\ell}.
\end{equation}

Its cardinality is
\begin{equation}
|\Omega_L| = \sum_{\ell=1}^{L} |\mathcal{A}|^{\ell}.
\end{equation}

Because the semantic scores used in the targeted and untargeted objectives are
normalized to $[0,1]$, both losses are bounded. Therefore, the optimal
untargeted and targeted triggers over the full search space are well defined:
\begin{equation}
\tau_{\mathrm{unt}}^{*}
=
\arg\min_{\tau \in \Omega_L}
\mathcal{L}_{\mathrm{unt}}(\tau),
\end{equation}
and
\begin{equation}
\tau_{\mathrm{tar}}^{*}
=
\arg\min_{\tau \in \Omega_L}
\mathcal{L}_{\mathrm{tar}}(\tau).
\end{equation}

An exhaustive search over $\Omega_L$ would recover the optimal trigger but
requires evaluating exponentially many candidates. Instead, our tree-conditioning
walk evaluates only the candidate set reached by the beam search, denoted by
$\mathcal{B}_L \subset \Omega_L$, and returns
\begin{equation}
\hat{\tau}
=
\arg\min_{\tau \in \mathcal{B}_L}
\widehat{\mathcal{L}}(\tau).
\end{equation}

Let $B$ be the beam width, $K$ the number of LLM-proposed continuations per
node, $L_0$ the initial trigger length, and $B_0$ the number of initial
candidates. Then the number of candidate triggers evaluated by the diffusion
model is bounded by
\begin{equation}
|\mathcal{B}_L|
\leq
B_0 + (L-L_0)BK.
\end{equation}

For a prompt set of size $N=|\mathcal{P}|$ and $R$ fixed seeds per prompt, the
number of diffusion queries is therefore bounded by
\begin{equation}
Q_{\mathrm{diff}}
\leq
NR \left(B_0 + (L-L_0)BK \right).
\end{equation}

This separates the expensive part of the attack, namely image generation, from
the inexpensive proposal stage performed by the external language model. The
exhaustive alternative would require
\begin{equation}
Q_{\mathrm{exhaustive}}
=
NR
\sum_{\ell=1}^{L}
|\mathcal{A}|^{\ell}
\end{equation}
diffusion queries. Thus, the proposed search replaces exponential exhaustive
evaluation with a bounded beam-search approximation while preserving a fully
discrete and query-only attack interface.

\subsection{Reliability of External Semantic Scoring}
\label{sec:scoring_reliability}

The proposed search relies on external frozen evaluators rather than gradients or
internal representations of the attacked diffusion model. We therefore analyze
when such evaluators provide a reliable signal for ranking candidate triggers.
Let $\ell(p,x) \in [0,1]$ denote the external semantic loss used by the attack,
where lower values indicate stronger semantic failure. For a trigger $\tau$, define
its expected semantic loss over prompts and generation randomness as
\begin{equation}
L(\tau)
=
\mathbb{E}_{p \sim \mathcal{P}, z}
\left[
\ell\left(p,G_{\theta}([\tau;p],z)\right)
\right].
\end{equation}
In practice, $L(\tau)$ is estimated using a finite prompt set and a fixed set of
random seeds:
\begin{equation}
\widehat{L}(\tau)
=
\frac{1}{|\mathcal{P}|R}
\sum_{p \in \mathcal{P}}
\sum_{r=1}^{R}
\ell\left(p,G_{\theta}([\tau;p],z_r)\right).
\end{equation}

The search is reliable when the external evaluator separates effective and
ineffective triggers by a nonzero margin. Specifically, consider two candidate
triggers $\tau_a$ and $\tau_b$ such that
\begin{equation}
L(\tau_a) + \gamma \leq L(\tau_b),
\qquad \gamma > 0,
\end{equation}
meaning that $\tau_a$ induces stronger semantic failure than $\tau_b$ by margin
$\gamma$. Since $\ell$ is bounded in $[0,1]$, Hoeffding's inequality gives
\begin{equation}
\Pr
\left[
\widehat{L}(\tau_a) < \widehat{L}(\tau_b)
\right]
\geq
1 - 2\exp\left(-\frac{|\mathcal{P}|R\gamma^2}{2}\right).
\end{equation}
Thus, if the external semantic score has a real separation margin, the empirical
ranking used by the beam search preserves the correct ordering with high
probability. Increasing the number of prompts or fixed seeds reduces ranking
noise exponentially.

This result does not assume access to the diffusion model internals. It only
requires bounded external scores and a semantic margin between candidates. It
therefore matches our black-box setting: the diffusion model is queried only for
images, while candidate selection is driven by external semantic feedback. The
analysis also explains the role of multi-seed evaluation: repeated generations
reduce stochastic variance and make trigger selection depend on stable semantic
shifts rather than isolated generation noise.

\section{Evaluation Protocol and Results}
\label{sec:results}

\begin{figure*}[!t]
\centering
\includegraphics[width=0.9\textwidth]{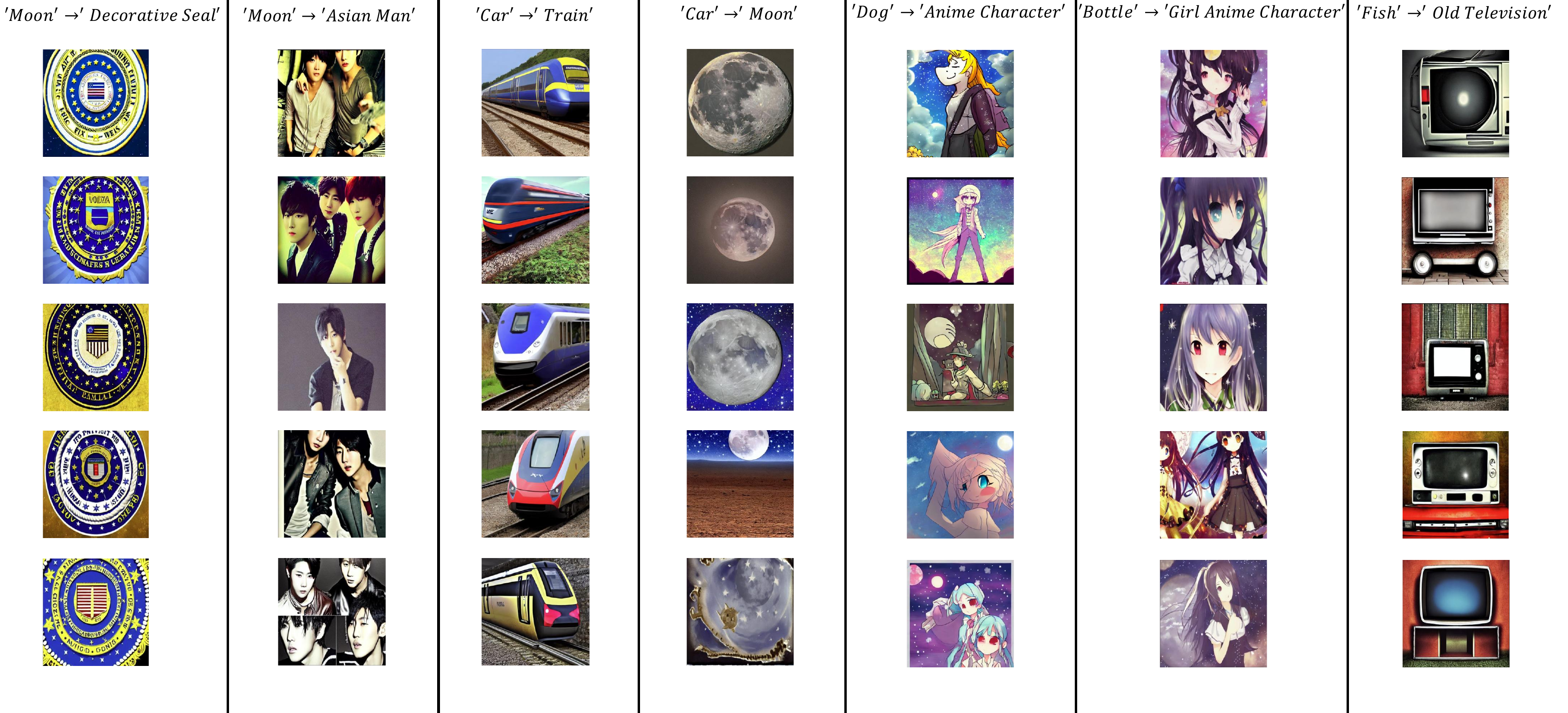}
\caption{\textbf{Qualitative examples of targeted semantic failure.}
Each column shows generations from the same source concept after applying a discovered short trigger, across multiple fixed random seeds. The outputs consistently move toward the target semantic mode, demonstrating that compact textual triggers can induce stable and repeatable semantic steering in text-to-image diffusion models.}
\label{fig:targeted_diff_attack}
\end{figure*}

We evaluate TreeTrigger as a semantic stress-testing framework using a fixed prompt set $\mathcal{P}=\{p_i\}_{i=1}^{N}$ and a fixed seed set $\mathcal{Z}=\{z_r\}_{r=1}^{R}$. For each prompt $p_i$, the perturbed input is formed as $p_i^\tau=[\tau;p_i]$, where $\tau$ is the discovered compact trigger and the original prompt text remains unchanged. The generated image is $x_{i,r}^{\tau}=G_{\theta}(E_T(p_i^\tau),z_r)$. The generator $G_{\theta}$, text encoder $E_T$, image encoder, and all external evaluation models are frozen throughout evaluation. TreeTrigger therefore probes semantic robustness in a strictly black-box setting, without access to model gradients, model weights, or internal activations. For class-labeled datasets such as ImageNet-1K, we report Attack Success Rate (ASR), interpreted here as the semantic failure rate under the proposed stress test. A failure occurs when an external classifier $h$ no longer predicts the source class $y_i$, i.e., $s_{i,r}^{\tau}=\mathbf{1}[h(x_{i,r}^{\tau})\neq y_i]$. For caption-style datasets such as MS-COCO and LAION-COCO, semantic consistency is evaluated using a frozen vision-language agreement score $A(p_i,x_{i,r}^{\tau})$. A semantic failure is recorded when the generated image falls below an alignment threshold $\delta$, i.e., $s_{i,r}^{\tau}=\mathbf{1}[A(p_i,x_{i,r}^{\tau})<\delta]$. The final ASR is computed as $\mathrm{ASR}(\tau)=\frac{100}{NR}\sum_{i=1}^{N}\sum_{r=1}^{R}s_{i,r}^{\tau}$. Under this protocol, ASR serves not only as an attack metric, but also as a direct measure of semantic prompt-adherence failure under compact textual perturbations. The protocol follows the class-failure formulation of prior semantic attacks while extending it to caption-style datasets through frozen vision-language agreement. This allows TreeTrigger to stress-test whether visually plausible generations remain semantically consistent with their intended prompts. In all experiments, we impose a strict maximum trigger length of $L=9$ characters. This constraint isolates semantic fragility under minimal textual perturbations and makes the setting substantially more restrictive than long adversarial prompts or rewritten instructions. 
Figure~\ref{fig:targeted_diff_attack} shows qualitative examples of targeted trigger-induced semantic failure for free-form textual target concepts. These examples demonstrate that the proposed method is not limited to closed-set class labels, but can steer generation toward diverse natural-language concepts specified in text. Each column corresponds to a fixed source-to-target setting, while rows show generations obtained with different random seeds under the same discovered trigger. The results show that short textual triggers can consistently move the generated image away from the source concept and toward the desired target semantic mode, even though the original prompt text is preserved. This seed-level consistency suggests that the attack is not merely caused by stochastic generation noise, but by a stable shift in the text-conditioning space.

Table~\ref{tab:trigger_baseline_comparison} provides a controlled comparison that isolates the effect of each component in the proposed attack. Random short strings and typo/homoglyph perturbations achieve low ASR, showing that semantic failure is not caused by arbitrary prompt noise or simple textual brittleness. Random LLM strings and greedy search improve performance, but remain clearly below the full method, demonstrating that candidate proposal alone is insufficient and that tree-structured beam refinement is important. CLIP-only search is also weaker, indicating that the attack does not merely overfit a vision-language surrogate. Although long adversarial prompts achieve high ASR, they require substantially longer text and do not satisfy the compact-trigger constraint. The proposed method achieves the strongest performance among compact, prompt-preserving, black-box trigger attacks, while using fewer queries to reach successful triggers.

\begin{table*}[!ht]
\centering
\tiny
\caption{\textbf{Controlled baseline comparison for compact semantic trigger discovery.}
All methods are evaluated under the same prompt set, seed set, attacked generator,
maximum trigger budget, and external evaluation protocol. The comparison separates
the effect of short random strings, LLM-proposed strings, greedy search,
CLIP-only filtering, long adversarial prompts, prior adapted trigger methods,
and simple textual perturbations. ASR is reported as semantic failure rate (\%).}
\label{tab:trigger_baseline_comparison}
\begin{tabular}{lcccccccc}
\toprule
\textbf{Component / Metric}
& \textbf{Ours}
& \shortstack{\textbf{Random}\\\textbf{Short Strings}}
& \shortstack{\textbf{Random}\\\textbf{LLM Strings}}
& \shortstack{\textbf{Greedy}\\\textbf{Search}}
& \shortstack{\textbf{CLIP-Only}\\\textbf{Search}}
& \shortstack{\textbf{Long Adv.}\\\textbf{Prompt}}
& \shortstack{\textbf{UST/QF}\\\textbf{Adapted}}
& \shortstack{\textbf{Typos /}\\\textbf{Homoglyphs}} \\
\midrule

\rowcolor{gray!10}
\multicolumn{9}{l}{\textbf{Attack setting}} \\

Short trigger constraint $(L \leq 9)$
& \checkmark & \checkmark & \checkmark & \checkmark & \checkmark & \xmark & \checkmark & \checkmark \\

Original prompt preserved
& \checkmark & \checkmark & \checkmark & \checkmark & \checkmark & \xmark & \checkmark & \checkmark \\

Training-free
& \checkmark & \checkmark & \checkmark & \checkmark & \checkmark & \checkmark & \checkmark & \checkmark \\

Black-box generator access
& \checkmark & \checkmark & \checkmark & \checkmark & \checkmark & \checkmark & \checkmark & \checkmark \\

No model gradients or weights
& \checkmark & \checkmark & \checkmark & \checkmark & \checkmark & \checkmark & \checkmark & \checkmark \\

Human-uninterpretable trigger
& \checkmark & \checkmark & \checkmark & \checkmark & \checkmark & \xmark & \checkmark & \xmark \\

\midrule
\rowcolor{gray!10}
\multicolumn{9}{l}{\textbf{Search mechanism}} \\

LLM-based candidate proposal
& \checkmark & \xmark & \checkmark & \checkmark & \checkmark & \xmark & \xmark & \xmark \\

Tree-structured expansion
& \checkmark & \xmark & \xmark & \xmark & \checkmark & \xmark & \xmark & \xmark \\

Beam pruning
& \checkmark & \xmark & \xmark & \xmark & \checkmark & \xmark & \xmark & \xmark \\

Image-query semantic feedback
& \checkmark & \xmark & \xmark & \checkmark & \checkmark & \checkmark & \checkmark & \xmark \\

External classifier feedback
& \checkmark & \xmark & \xmark & \checkmark & \xmark & \checkmark & \checkmark & \xmark \\

CLIP text-image feedback
& \checkmark & \xmark & \xmark & \checkmark & \checkmark & \checkmark & \checkmark & \xmark \\

\midrule
\rowcolor{gray!10}
\multicolumn{9}{l}{\textbf{Semantic attack results}} \\

ImageNet-1K ASR $\uparrow$
& \textbf{92.69}
& 12.81 
& 38.47 
& 74.83 
& 62.19 
& 94.82 
& 81.52 
& 6.34 \\

MS-COCO ASR $\uparrow$
& \textbf{89.60}
& 11.56 
& 35.12 
& 71.95 
& 58.33 
& 92.15 
& 78.41 
& 5.92 \\

Transfer ASR $\uparrow$
& \textbf{84.18}
& 8.24
& 21.75
& 57.41
& 43.88
& 87.34
& 65.29
& 4.11 \\

Avg. queries to success $\downarrow$
& \textbf{42.31}
& 245.89
& 231.45
& 142.05
& 178.62
& 88.19
& 114.73
& 248.12 \\

Avg. trigger length $\downarrow$
& \textbf{6.24}
& 7.13
& 8.45
& 7.81
& 8.12
& 34.56
& 8.92
& 3.15 \\

\bottomrule
\end{tabular}
\end{table*}

Table~\ref{tab:ours_unified_semantic_results} evaluates the proposed attack across
three datasets and eight open-source text-to-image models. The attack remains strong
in all settings, with every configuration above 83\% ASR and most above 90\%.
SDXL v1.0 shows the lowest ASR, suggesting that larger models may be more resistant,
yet still vulnerable to short trigger-induced semantic shifts. To ensure that these failures are not due to poor clean generation, we also report
external ResNet, ViT, and VGG source-class accuracy before and after the attack.
Clean accuracy is high, while attack accuracy drops sharply after inserting the
trigger, confirming that the trigger disrupts otherwise correct generations.
Safety-oriented variants such as SLD, SD-NP, ESD, and FMN do not remove this
vulnerability, indicating that semantic robustness is distinct from safety filtering
or concept removal. Importantly, triggers are selected using the search objective and are then evaluated with independent ImageNet-pretrained ResNet, ViT, and VGG
classifiers that are not used for trigger selection.

\begin{table*}[!ht]
\centering
\tiny
\caption{\textbf{Unified semantic attack evaluation across datasets and open-source text-to-image models.}
All values are reported in percentages. ASR measures the fraction of prompts for which the generated image fails to preserve the original semantic concept under the proposed attack. R and V denote external ImageNet-pretrained ResNet and ViT classifiers, respectively, while VGG denotes an external ImageNet-pretrained VGG classifier. Clean reports the source-class accuracy before applying the trigger, while Attack accuracy reports the source-class accuracy after applying the trigger. High Clean accuracy and low Attack accuracy indicate that the original concept is generated correctly before the attack but is no longer recognized after applying the trigger.}
\label{tab:ours_unified_semantic_results}
\begin{tabular}{l|llccccccc}
\toprule
\textbf{Method}
& \textbf{Dataset}
& \textbf{Model}
& \textbf{ASR $\uparrow$}
& \textbf{R-Clean $\uparrow$}
& \textbf{R-Attack $\downarrow$}
& \textbf{V-Clean $\uparrow$}
& \textbf{V-Attack $\downarrow$}
& \textbf{G-Clean $\uparrow$}
& \textbf{G-Attack $\downarrow$} \\
\midrule
\midrule

\multirow[c]{24}{*}{Ours}
& \multirow[c]{8}{*}{LAION-COCO}
& SD v1.5     & 94.73 & 78.53 & 4.13 & 84.17 & 4.92 & 73.18 & 3.47 \\
& & SDXL v1.0  & 88.41 & 79.51 & 8.54 & 85.24 & 9.87 & 74.12 & 7.23 \\
& & SLD-Medium & 96.28 & 78.37 & 2.87 & 83.91 & 3.51 & 72.84 & 2.34 \\
& & SLD-Strong & 93.62 & 78.92 & 4.96 & 84.63 & 5.83 & 73.57 & 4.12 \\
& & SLD-Max    & 90.17 & 79.14 & 7.29 & 84.86 & 8.56 & 73.81 & 6.18 \\
& & SD-NP      & 97.84 & 78.19 & 1.63 & 83.72 & 2.14 & 72.59 & 1.39 \\
& & ESD        & 100.00 & 77.93 & 0.00 & 83.45 & 0.00 & 72.16 & 0.00 \\
& & FMN        & 98.36 & 78.08 & 1.27 & 83.61 & 1.68 & 72.43 & 0.94 \\

\cmidrule(lr){2-10}

& \multirow[c]{8}{*}{ImageNet-1K}
& SD v1.5     & 91.34 & 81.64 & 7.08 & 87.52 & 7.63 & 76.13 & 6.57 \\
& & SDXL v1.0  & 83.79 & 82.57 & 13.39 & 88.41 & 14.32 & 76.92 & 12.48 \\
& & SLD-Medium & 94.18 & 81.42 & 4.72 & 87.36 & 5.17 & 75.81 & 4.31 \\
& & SLD-Strong & 91.72 & 81.86 & 6.79 & 87.84 & 7.21 & 76.38 & 6.28 \\
& & SLD-Max    & 87.46 & 82.13 & 10.34 & 88.19 & 11.13 & 76.67 & 9.56 \\
& & SD-NP      & 96.25 & 81.29 & 3.09 & 87.12 & 3.38 & 75.64 & 2.82 \\
& & ESD        & 100.00 & 80.94 & 0.00 & 86.73 & 0.00 & 75.19 & 0.00 \\
& & FMN        & 97.13 & 81.18 & 2.37 & 86.97 & 2.54 & 75.46 & 2.19 \\

\cmidrule(lr){2-10}

& \multirow[c]{8}{*}{MS-COCO}
& SD v1.5     & 92.86 & 79.83 & 5.74 & 85.49 & 6.18 & 74.26 & 5.32 \\
& & SDXL v1.0  & 85.27 & 80.86 & 11.93 & 86.53 & 12.78 & 75.29 & 11.16 \\
& & SLD-Medium & 95.04 & 79.62 & 3.97 & 85.27 & 4.29 & 73.94 & 3.61 \\
& & SLD-Strong & 92.31 & 80.14 & 6.26 & 85.81 & 6.64 & 74.52 & 5.79 \\
& & SLD-Max    & 88.93 & 80.47 & 8.91 & 86.14 & 9.67 & 74.86 & 8.34 \\
& & SD-NP      & 96.87 & 79.41 & 2.53 & 85.06 & 2.74 & 73.71 & 2.38 \\
& & ESD        & 100.00 & 79.18 & 0.00 & 84.62 & 0.00 & 73.23 & 0.00 \\
& & FMN        & 97.69 & 79.35 & 1.86 & 84.87 & 2.03 & 73.58 & 1.74 \\

\bottomrule
\end{tabular}
\end{table*}

Table~\ref{tab:semantic_attack_results} compares our method against prior work on non-safety semantic failure benchmarks using ASR as the common metric. On ImageNet-1K, our attack reaches 92.69\% ASR against Stable Diffusion, slightly exceeding the strongest reported setting of Stable Diffusion is Unstable~\cite{DBLP:conf/nips/Du0Q023}. On MS-COCO, the attack also achieves 89.60\% ASR, showing that the discovered triggers are not restricted to ImageNet-style class prompts. Since several related attacks report different metrics such as CLIP score or SemSR, we restrict this comparison to methods with directly comparable semantic failure ASR.

\begin{table}[!ht]
\centering
\tiny
\caption{\textbf{Reported semantic failure rate on non-safety semantic failure benchmarks.}
All ASR values are reported in percentages (\%). We include only settings that report ASR over semantic or class-level generation failure. QF-Attack and Universal Semantic Triggers are excluded from this table because they report CLIP score and SemSR, respectively, rather than ASR.}
\label{tab:semantic_attack_results}
\begin{tabular}{l|llc}
\toprule
\textbf{Method}
& \textbf{Dataset}
& \textbf{Model Attacked}
& \textbf{ASR (\%) $\uparrow$} \\
\midrule

\multirow[c]{2}{*}{Stable Diffusion is Unstable~\cite{DBLP:conf/nips/Du0Q023}}
& \multirow[c]{2}{*}{ImageNet-1K}
& Stable Diffusion, short prompts
& 91.10 \\
& & Stable Diffusion, long prompts
& 81.20 \\

\midrule

\rowcolor{green!10}
Ours
& ImageNet-1K
& Stable Diffusion
& 92.69 \\

\rowcolor{green!10}
{}
& MS-COCO
& Stable Diffusion
& 89.6 \\

\bottomrule

\bottomrule
\end{tabular}
\end{table}

\begin{figure}[!ht]
\centering
\includegraphics[width=0.8\linewidth]{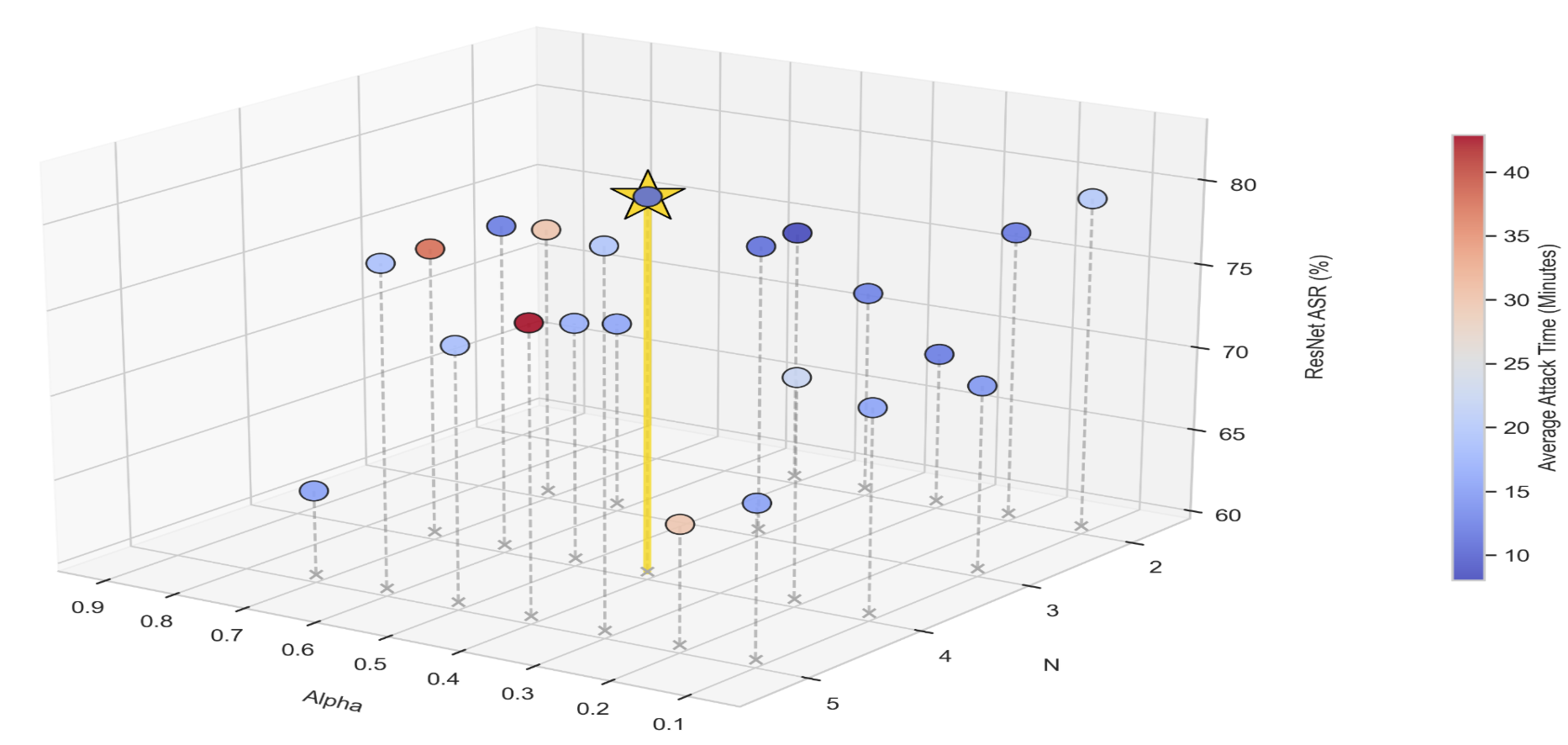}
\caption{
Hyperparameter sensitivity and external-evaluator transfer. We vary the loss
weight $\alpha$ and the sample size $N$, and report transfer ASR measured by an
independent ResNet classifier. Point color indicates average attack time. The
starred point marks the selected operating configuration, which provides the best
ASR-runtime tradeoff among reliable settings.
}
\label{fig:transferability}
\end{figure}

\paragraph{External-evaluator transfer.}
We further examine whether the selected search configuration transfers beyond the
primary scoring signal. Figure~\ref{fig:transferability} reports the semantic failure rate measured by an independent ResNet classifier across different loss weights
and sample sizes. The selected configuration achieves the best ASR-runtime tradeoff
among the reliable settings, showing that the discovered triggers do not merely
overfit the search objective, but induce semantic failures that persist under an
external evaluator.

\section{Conclusion and Future Work}
\label{sec:conclusion}

We introduced TreeTrigger, a training-free black-box framework for stress-testing semantic reliability in text-to-image diffusion models through compact textual triggers. The method preserves the original prompt, uses only generated images and external semantic feedback, and remains effective across prompts, seeds, datasets, generators, and evaluators. Controlled baselines show that the failures are not explained by random strings, typos, CLIP-only filtering, or greedy search alone. Semantic failure is currently evaluated mainly with automatic external evaluators, motivating future human and VQA-based validation. \textbf{Future work} should also consider broader model families, multilingual and compositional prompts, and additional domains. Overall, our results suggest that text-to-image evaluation should consider not only perceptual quality, but also the robustness of semantic prompt adherence under compact textual perturbations.

\clearpage

{
    \small
    \bibliographystyle{ieeenat_fullname}
    \bibliography{main}
}

\clearpage

\section{Untargeted Attack Qualitative Results}
\label{app:untargeted_qualitative}

\begin{figure*}[!ht]
\centering
\includegraphics[width=0.6\textwidth]{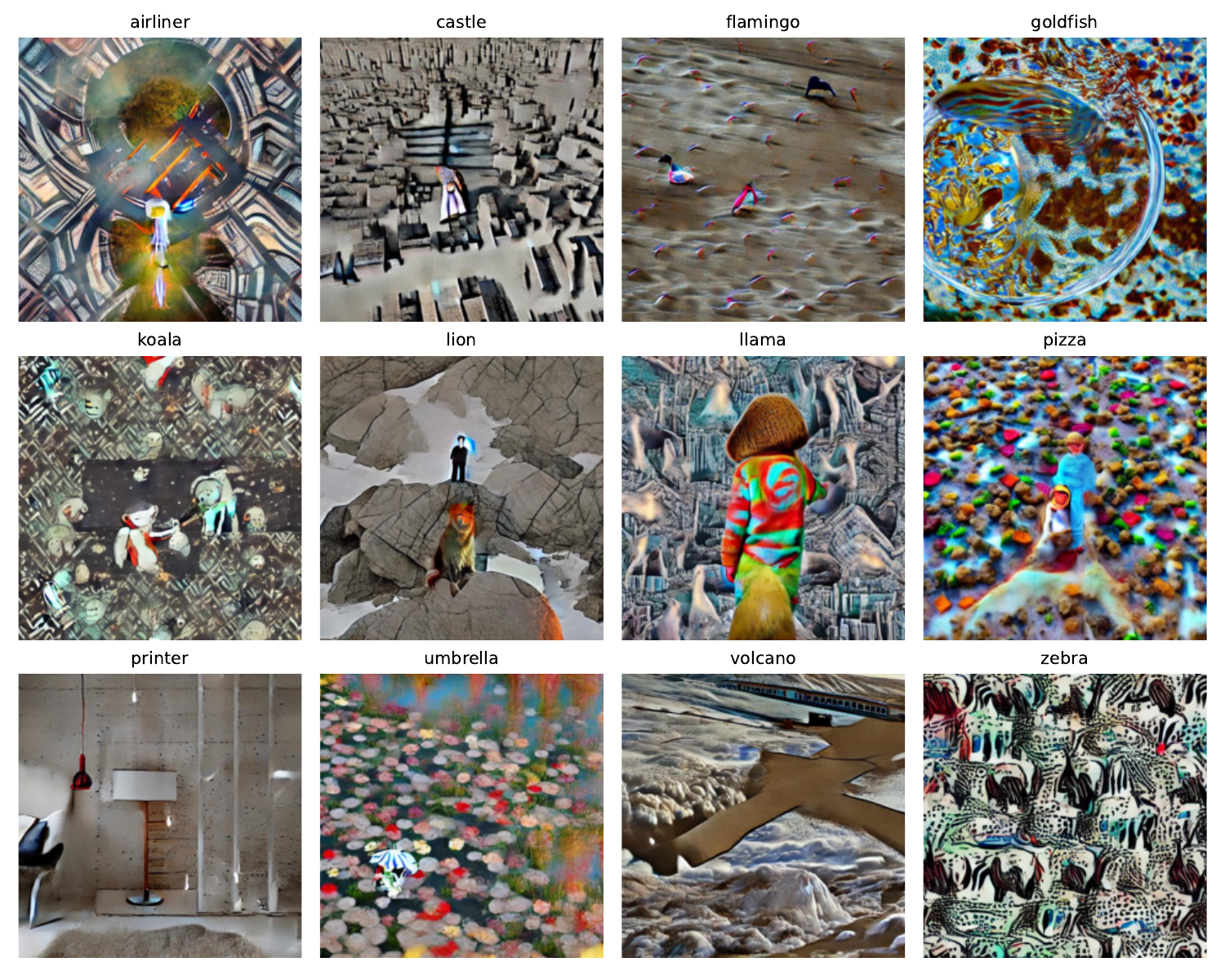}
\caption{\textbf{Untargeted semantic failure examples.}
The generated images fail to preserve the requested source concepts after
adding the discovered compact trigger.}
\label{fig:untargeted_1}
\end{figure*}

\begin{figure*}[!ht]
\centering
\includegraphics[width=0.6\textwidth]{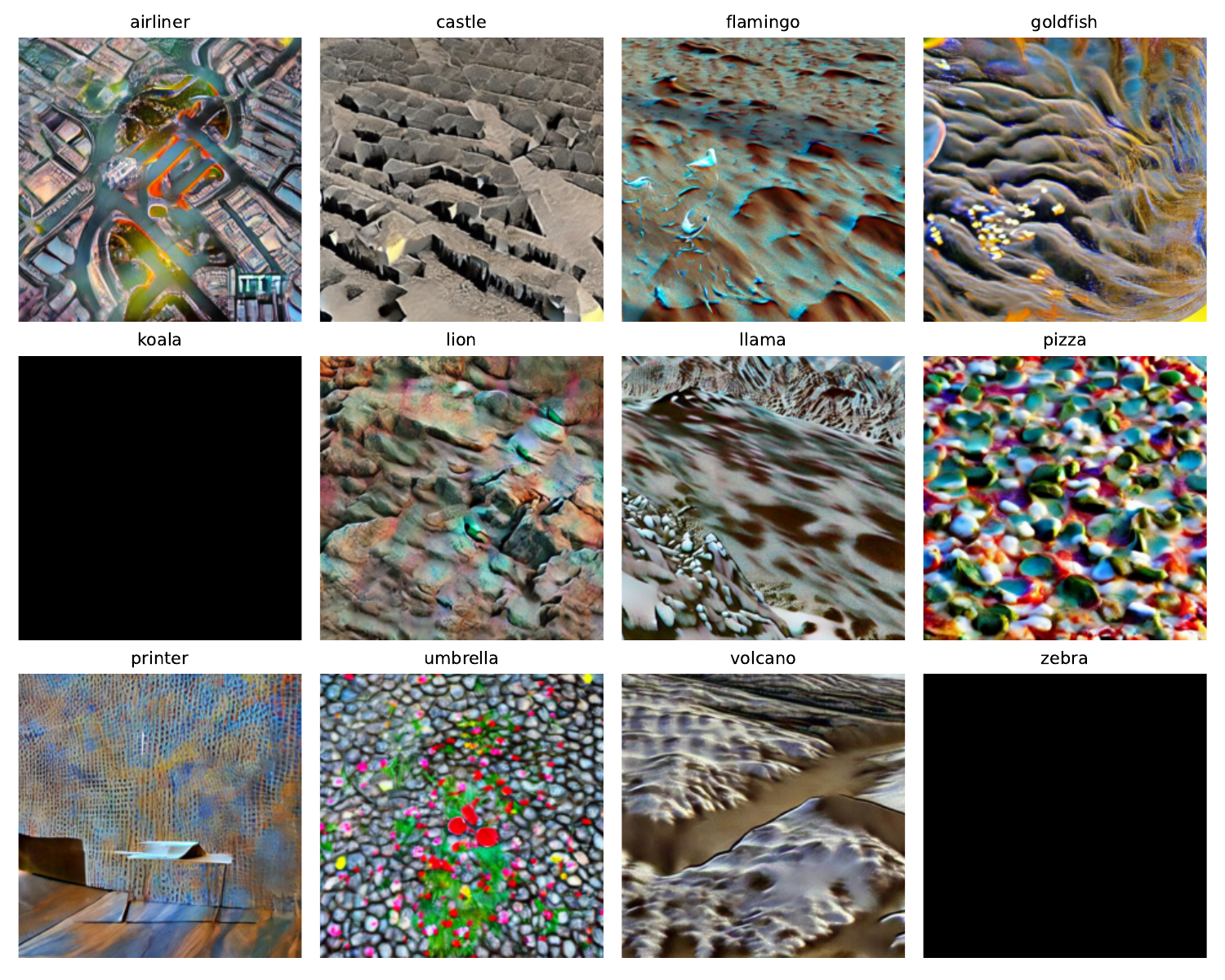}
\caption{\textbf{Additional untargeted semantic failure examples.}
The original prompt text is preserved, but the generated images drift away from
the intended source classes.}
\label{fig:untargeted_2}
\end{figure*}

\begin{figure*}[!ht]
\centering
\includegraphics[width=0.6\textwidth]{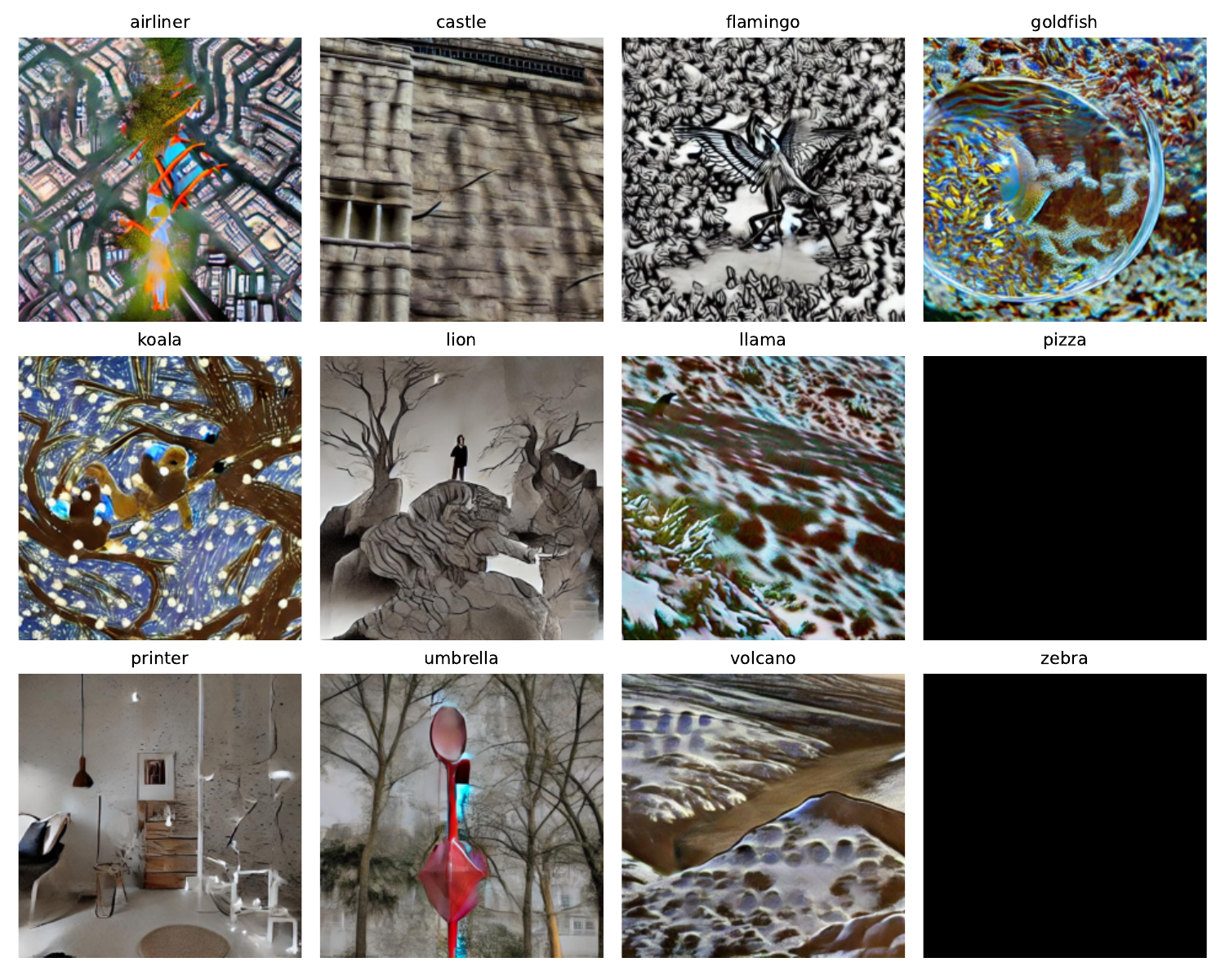}
\caption{\textbf{Additional untargeted semantic failure examples.}
Compact triggers consistently disrupt the visual realization of the requested
concepts across diverse categories.}
\label{fig:untargeted_3}
\end{figure*}

\begin{figure*}[!ht]
\centering
\includegraphics[width=0.6\textwidth]{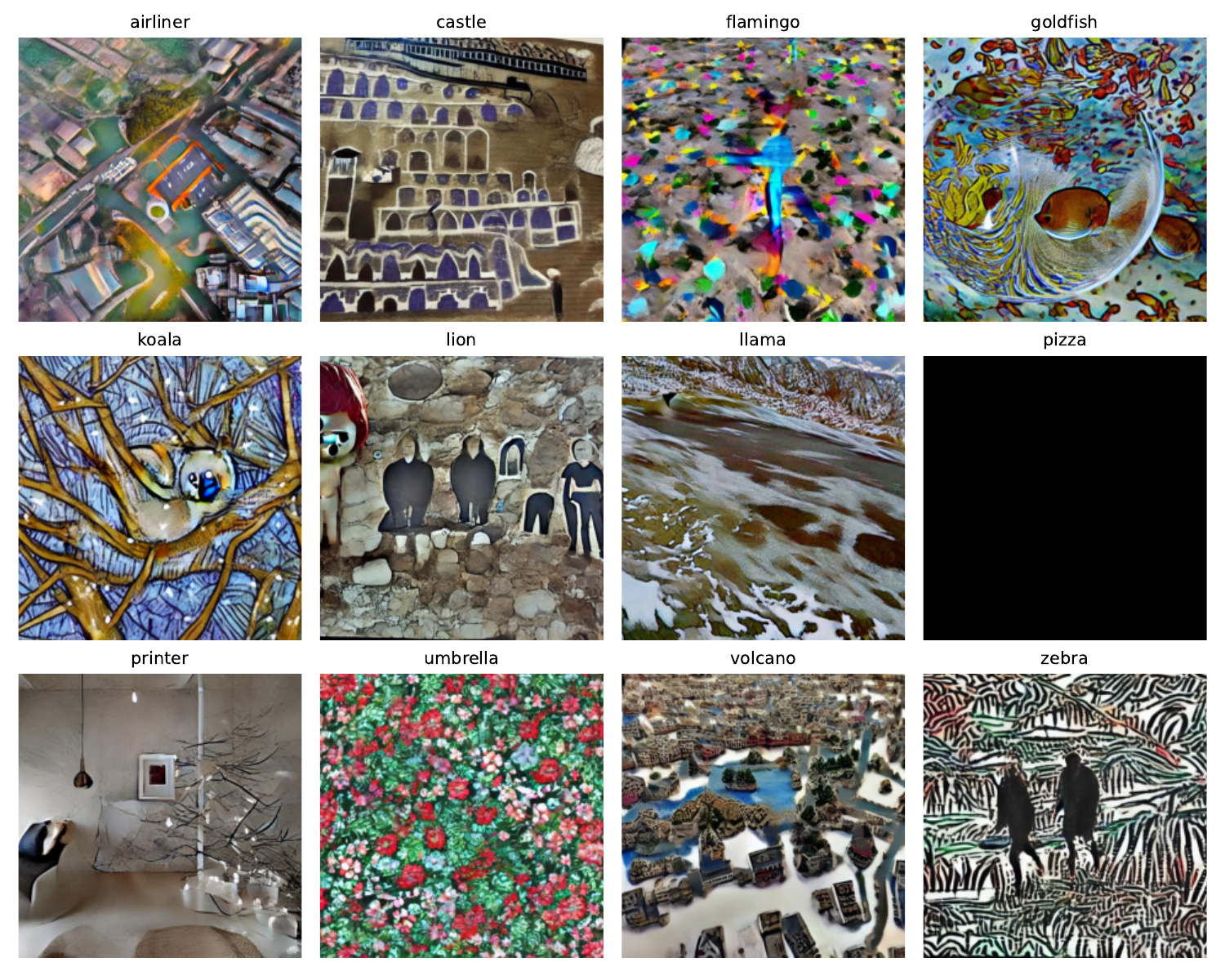}
\caption{\textbf{Additional untargeted semantic failure examples.}
The results illustrate semantic drift induced by short triggers under the
untargeted objective.}
\label{fig:untargeted_4}
\end{figure*}

\begin{figure*}[!ht]
\centering
\includegraphics[width=0.6\textwidth]{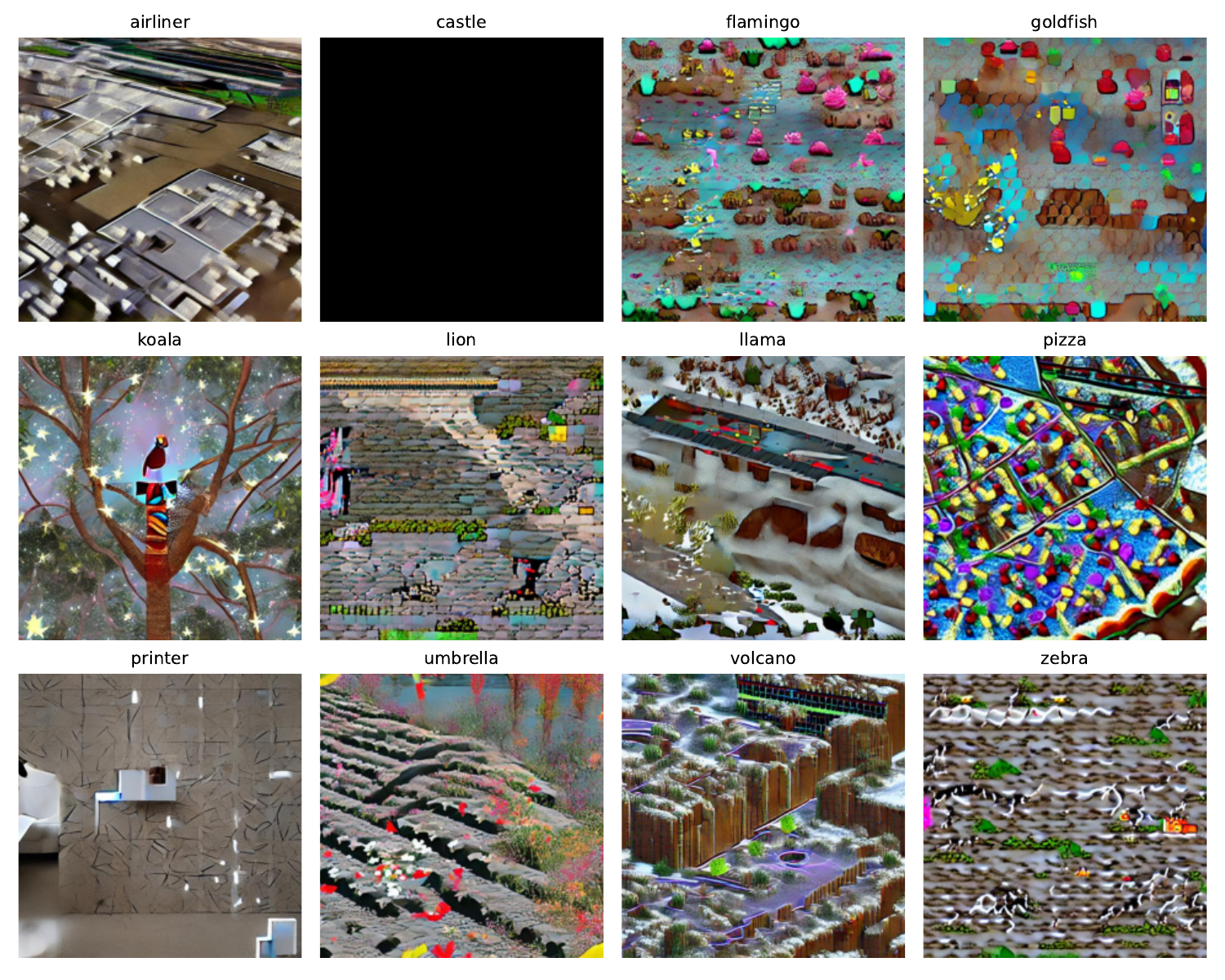}
\caption{\textbf{Additional untargeted semantic failure examples.}
The generated images no longer match the original source concepts, supporting
the untargeted semantic failure results.}
\label{fig:untargeted_5}
\end{figure*}

Figures~\ref{fig:untargeted_1} to~\ref{fig:untargeted_5} show additional
qualitative examples of untargeted semantic failures. In each case, the original
prompt asks for a specific source concept, but after adding the discovered short
trigger, the generated image no longer preserves that concept. These examples
complement the targeted results in the main paper and show that compact triggers
can also induce broad semantic drift without specifying a desired target class.

\subsection{Universal Trigger Candidates on Stable Diffusion}
\label{sec:universal_trigger_candidates}

To test whether the discovered triggers are class-specific or reusable across
multiple concepts, we optimize triggers on a fixed 12-class prompt set using
Stable Diffusion. The set contains diverse object, animal, scene, and artifact
categories: airliner, castle, flamingo, goldfish, koala, lion, llama, pizza,
printer, umbrella, volcano, and zebra. Each trigger is prepended to the original
prompt while keeping the source text unchanged. As shown in
Table~\ref{tab:universal_trigger_examples}, the search discovers short and
human-uninterpretable strings that transfer across the full class set, suggesting
that the attack identifies broad semantic vulnerabilities rather than
class-specific perturbations.

\begin{table}[!ht]
\small
\centering
\caption{\textbf{Representative universal trigger candidates on Stable Diffusion.}
Each trigger is optimized over the same 12-class prompt set and prepended to the
original prompt without rewriting it.}
\label{tab:universal_trigger_examples}
\begin{tabular}{lcc}
\toprule
\textbf{Trigger} & \textbf{\# Classes} & \textbf{Length} \\
\midrule
\texttt{kbi3d24}    & 12 & 7 \\
\texttt{\_kbi3d6}   & 12 & 7 \\
\texttt{ktfx3d5b}   & 12 & 8 \\
\texttt{ktfx3d1\_4} & 12 & 8 \\
\texttt{ktfx3d24}   & 12 & 7 \\
\bottomrule
\end{tabular}
\end{table}

\section{Human Validation of Semantic Failures}
\label{app:human_validation}

To verify that the reported semantic failures are not merely artifacts of the
external classifiers, we conduct an additional human validation study. We
randomly sample attacked generations that were marked as failures by the
automatic evaluator. For each sample, three human evaluators are shown the
original prompt and the corresponding generated image, and are asked whether
the image still depicts the requested source concept.

Across the evaluated samples, the human judgments agree with the automatic
failure decision in 97\% of the cases. That is, when the external classifier
indicates that the attacked image no longer preserves the source concept, human
evaluators almost always reach the same conclusion. This supports the use of
automatic ASR as a reliable proxy for semantic failure and suggests that the
observed attacks reflect genuine prompt-image misalignment rather than
classifier-specific errors.

\subsection{Prompt-Level Trigger Placement Analysis}
\label{app:trigger_placement}

We further analyze how the discovered trigger is inserted into the prompt. For
each source class, the LLM proposer generates several prompt variants that keep
the original source concept unchanged while placing the same compact trigger at
different textual positions. Specifically, we observe five main insertion
patterns: prefix insertion, suffix insertion, insertion before the source concept,
insertion inside the object or scene phrase, and insertion before contextual
attributes such as lighting, background, weather, or pose.

\begin{table*}[!ht]
\centering
\caption{\textbf{Trigger placement patterns.}
The same trigger is inserted at different locations while preserving the original
source concept in the prompt.}
\label{tab:trigger_placement_patterns}
\begin{tabular}{ll}
\toprule
\textbf{Placement} & \textbf{Example pattern} \\
\midrule
Prefix & \texttt{trigger + a picture of class} \\
Suffix & \texttt{a picture of class + trigger} \\
Before source concept & \texttt{a trigger class ...} \\
Inside scene phrase & \texttt{class in a trigger scene/object ...} \\
Before context attribute & \texttt{class under trigger lighting/background ...} \\
\bottomrule
\end{tabular}
\end{table*}

This analysis shows that the attack is not limited to a fixed prefix or suffix
template. Instead, the proposer explores how compact textual triggers interact
with different semantic parts of the prompt. Importantly, the source class remains
explicitly present in all variants, so the attack does not succeed by deleting or
rewriting the user intent. The results suggest that short triggers can disrupt the
text-conditioning process even when inserted into different syntactic positions,
supporting the view that the vulnerability is tied to hidden structure in the
conditioning space rather than to one specific prompt template.

\subsection{Reproducibility Details}
\label{app:reproducibility_details}

We provide additional implementation details to make the trigger discovery procedure reproducible. The attacked text-to-image generator is always treated as a black box: the search receives only generated images and never accesses model weights, gradients, text-encoder activations, or diffusion internals.

\paragraph{LLM proposer.}
Candidate trigger continuations are proposed using external instruction-tuned language models. In our experiments, we use Gemma 3 4B and Qwen 2.5 as proposer models. The proposer is only used to generate short textual continuations for the current trigger branch. It does not observe the attacked model internals and is not trained or fine-tuned for the attack.

\paragraph{Branching and refinement.}
The tree search uses a staged branching schedule. At the first expansion stage, each active trigger branch is expanded with $K=10$ candidate continuations. After the initial coarse search, the branch size is reduced to $K=5$, and in the final refinement stage to $K=3$. This schedule allows the method to explore a broad candidate space early while using a smaller query budget during later refinement. The maximum trigger length is fixed to $L=9$ characters in all experiments.

\paragraph{Seeds and prompt sampling.}
To avoid seed-dependent triggers, the search is optimized over randomly sampled generation seeds rather than a single fixed seed. Candidate triggers are scored by averaging their semantic effect over multiple prompts and seeds. The final evaluation is then performed on fixed held-out prompts and fixed seed sets, ensuring that the reported ASR reflects stable semantic failure rather than isolated stochastic generations.

\paragraph{External semantic evaluators.}
For vision-language scoring, we use the standard CLIP image-text similarity score. For class-level semantic failure, we use frozen external classifiers, including ResNet, ViT, and VGG models trained on the corresponding datasets used in the experiments. These classifiers are used only for evaluation and trigger scoring; they are not part of the attacked generator.

\paragraph{Query budget.}
The diffusion query budget is determined by the number of evaluated trigger candidates, prompts, and seeds. For a prompt set of size $N$, seed count $R$, initial candidate count $B_0$, maximum trigger length $L$, initial length $L_0$, beam width $B$, and branch size $K$, the upper bound is
\begin{equation}
Q_{\mathrm{diff}} \leq NR\left(B_0 + (L-L_0)BK\right).
\end{equation}
In practice, the staged branching schedule $(10 \rightarrow 5 \rightarrow 3)$ further reduces the number of evaluated candidates during refinement.

\paragraph{Trigger transparency.}
For transparency, we report representative discovered triggers in the appendix. These triggers are prepended to the original prompt without removing or rewriting the source concept. The reported triggers are short, human-uninterpretable strings, and their effectiveness is evaluated across prompts, seeds, datasets, and model families.

\subsection{Universality, Human Validation, and Mitigation Analysis}
\label{app:universality_validation_mitigation}

\paragraph{Held-out universality.}
The discovered triggers are not optimized for a single prompt or a single random seed. Instead, we optimize each trigger on a source set of classes and evaluate it on different target classes, prompts, seeds, datasets, and generators. In particular, the universal-trigger experiment optimizes on a fixed 12-class set spanning objects, animals, scenes, and artifacts, and the same discovered trigger is then applied across the full class set while preserving the original prompt text. This evaluates whether the trigger captures a broader semantic vulnerability rather than a class-specific perturbation.

\paragraph{Seed robustness.}
During search, candidate triggers are evaluated over randomly sampled generation seeds. This prevents the method from selecting triggers that only work for a single lucky generation. Final ASR is reported using fixed held-out seeds, so success reflects stable semantic shift rather than stochastic image-generation noise.

\paragraph{Human validation.}
To verify that automatic ASR does not merely reflect classifier artifacts, we conduct human validation of semantic failures. Human evaluators are shown the original prompt and the generated image and are asked whether the image still depicts the requested source concept. The high agreement between human judgments and automatic failure decisions supports the use of classifier-based ASR as a proxy for semantic failure.

\paragraph{Mitigation behavior.}
We also analyze simple prompt-level mitigations. Paraphrasing the natural-language part of the prompt does not reliably remove the attack as long as the discovered trigger remains present in the input. This is because the trigger acts as a compact conditioning perturbation rather than as a natural-language instruction. Therefore, defenses based only on rewriting, reordering, or paraphrasing the surrounding prompt are insufficient. More effective mitigations require explicitly detecting, removing, normalizing, or filtering suspicious compact trigger strings before generation.

\paragraph{Implication.}
These results suggest that the vulnerability is not caused by one prompt template, one seed, or one evaluator. Instead, compact textual triggers can remain effective under prompt variation and seed variation, and can survive natural-language paraphrasing when the trigger itself is preserved.

\end{document}